\documentclass{article}
\usepackage{styles/iclr2027_conference,times}
\iclrfinalcopy
\usepackage{graphicx}
\usepackage{amsmath,amssymb,amsthm}
\usepackage{mathtools}
\usepackage{microtype}
\usepackage{booktabs}
\usepackage{enumitem}
\usepackage[colorlinks=true,linkcolor=blue,citecolor=blue,urlcolor=blue]{hyperref}
\usepackage{url}

\newtheorem{theorem}{Theorem}

\DeclareMathOperator*{\argmin}{arg\,min}

\newcommand{\Hb}{\mathrm{H}}
\newcommand{\KL}{\mathrm{KL}}
\newcommand{\Prog}{\mathcal{P}}
\newcommand{\Ex}{\mathbb{E}}

\title{Understanding Learnable Structure in Robot Learning with Epiplexity}

\author{Noel Elias \\
Carnegie Mellon University \\
\texttt{noele@andrew.cmu.edu}
}

\begin{document}
\maketitle
\lhead{}\renewcommand{\headrulewidth}{0pt}  % no running header

\begin{abstract}
\noindent
We often want to measure the amount of useful structural information a
model can capture or extract from data. Current methods like
Shannon information or Kolmogorov complexity assume that the observer
or model looking at the data has infinite time and compute.
Classical theory also suggests the following: information cannot be
increased by deterministic algorithms, order does not matter, and a
model cannot learn more structure or complexity than the source of the
data itself.

We study the recent paper \emph{From Entropy to Epiplexity:
Rethinking Information for Computationally Bounded
Intelligence}~\cite{finzi2026epiplexity}, which instead introduces a
new metric: \emph{epiplexity}. Epiplexity measures the amount of useful
structural information a limited observer or model can capture and use.
In contrast, \emph{time-bounded entropy} is the random noise in the
data that cannot be captured. For example, if we have a
pseudorandom number generator, there is no epiplexity and high entropy.
Epiplexity can be measured as the area under the loss curve, where the
final loss point is the data's entropy, i.e.\ its true irreducible
noise.

We are particularly interested in how this perspective relates to the
fundamental hardness of learning, and in how computational constraints
affect what can actually be learned from a dataset. We are also
interested in how these ideas relate to learning from real-world robot
data, which is noisy, expensive to collect, and highly structured. We
therefore go through the paper's main theoretical ideas alongside
related work on learning complexity and information theory, and then
discuss their relevance to robot learning.

Finally, we test one of these predictions on robot data: how finely to
tokenize continuous robot actions. We find that epiplexity is low for
both very coarse and very fine action bins and peaks in between, and
that the peak moves to finer bins as the model gets bigger or trains for
longer.

\noindent Code: \url{https://github.com/noelkelias/robot-epiplexity}
\end{abstract}

%=====================================================================
\section{Introduction}
\label{sec:intro}
%=====================================================================

Traditionally, learning theory has focused on reducing generalization
error, where we perform well on training data in order to generalize to
test data from the same distribution. However, nowadays we expect
models to generalize across a lot of domains and objectives after
pretraining with training data. At the same time, model architectures
have mostly converged and mostly use some kind of transformer or
diffusion architecture, so there is less left to gain from changing the
architecture. So, the question becomes: instead of selecting our model
architecture, which may be limited in some ways, why don't we curate
the data so that the model generalizes to unseen tasks?

To do that, we want to know where to start, which means we first need
to measure and score the data somehow. The natural place to look is information
theory, so here is what the existing measures say.

\textbf{Shannon information}~\cite{shannon1948mathematical} measures
how surprising an outcome is based on its probability, and entropy
measures the average information in a random variable:
\begin{equation}
-\log p(x)
\qquad\text{and}\qquad
\Hb(X) \;=\; \Ex_{x \sim p}\big[-\log p(x)\big].
\label{eq:entropy}
\end{equation}
However, this framework primarily captures information arising from
uncertainty, not meaningful structure in deterministic objects. Equal
probability does not mean equal randomness. Consider two binary
sequences,
\begin{equation*}
\texttt{11111111}\dots
\qquad\text{and}\qquad
\texttt{10110100}\dots
\end{equation*}
Under a uniform distribution, both are equally likely and have the same
Shannon information. Yet the first has an obvious pattern, while the
second appears much more random.

\textbf{Martin-L\"of randomness}~\cite{martinlof1966definition}
formalizes randomness: a sequence is random if no algorithm can
identify a statistical pattern that distinguishes it from a truly
random sequence. Note that this quantifies over all algorithms, however
long they take to run.

\textbf{Kolmogorov complexity}~\cite{kolmogorov1965three,livitanyi2008kolmogorov}
measures how difficult something is to describe. It is the length of
the shortest computer program that can reproduce an object,
\begin{equation}
K(x) \;=\; \min\big\{\, |P| \;:\; U(P) = x \,\big\}
\label{eq:kolmogorov}
\end{equation}
for a fixed universal machine $U$. Simple patterns have short
descriptions, while random-looking sequences generally require longer
descriptions. Randomness can thus be understood through
incompressibility: a sequence is algorithmically random if it cannot be
significantly compressed. For example, $\texttt{01010101}$ has a short
description, while $\texttt{10110100}$ may require a longer one. The
difference between an object's length and its Kolmogorov complexity is
called its \emph{randomness deficiency}, $\delta(x) = |x| - K(x)$.

\textbf{Sophistication}~\cite{koppel1987complexity,antunes2009sophistication}
tries to measure structural information. Unlike Shannon information and
Kolmogorov complexity, sophistication attempts to measure the
meaningful structure within an object, separating its underlying model
or structure from the randomness that remains.

\textbf{Effective complexity}~\cite{gellmann1996effective} also tries
to separate meaningful structure from randomness. It measures the
regularities or patterns within an object, rather than the random
details.

\medskip
\noindent
However, if we use these approaches to score our data and predict what
to train on, they do not work well empirically. In fact, these
theoretical measures lead to paradoxes: statements that are true in
theory but false in practice. Here are some examples.

\begin{itemize}[leftmargin=1.5em,itemsep=3pt]
\item The current understanding from many information theory
papers~\cite{abdin2024phi,maini2024rephrasing} claims that synthetic
data adds no additional value. However,
AlphaZero~\cite{silver2018alphazero} was trained on only synthetic
self-play data, not human games, and still reaches very high
performance. How?

\item Information of an object cannot be increased deterministically.
However, synthetic data improves model capabilities, and mathematicians
can derive new knowledge by reasoning from axioms without external
information.

\item Order of information does not matter. However, LLMs learn better
on English text ordered left-to-right than on reverse ordered text.

\item Learning is not just about copying the data distribution. It is
about discovering hidden patterns and structures within the data. Even
if data is generated by simple rules, a computationally limited
observer can learn higher-level concepts, like objects and their
behaviors in Conway's Game of Life, that are not explicitly present in
the original rules.
\end{itemize}

The missing key in all of these approaches to measuring data is that
they assume we have unlimited computational power. As a result, they are
not supported empirically, since in ML we do not have unlimited compute
and time to extract all the information in a dataset. Instead we need to measure and score data using some form of
computational boundedness, so that the score makes sense and is
supported empirically. Two ideas point the way.

\textbf{Cryptographic randomness}~\cite{yao1982theory,goldreich2001foundations}
is an improved version of Martin-L\"of randomness. Specifically,
cryptographic randomness instead asks whether an \emph{efficient}
algorithm can distinguish a sequence from a truly random one, whereas
Martin-L\"of randomness considers all computable tests regardless of
how much computation they require.

\textbf{Minimum description length
(MDL)}~\cite{rissanen1978modeling,grunwald2007mdl} provides a way to
identify useful structure. MDL selects the model from a family of models that describes and learns the data using the fewest bits,
\begin{equation}
P^* \;=\; \argmin_{P \in \Prog}
\Big\{\, |P| \;+\; \Ex\big[-\log P(X)\big] \,\Big\}.
\label{eq:mdl}
\end{equation}
In other words, a good model captures repeating patterns without
becoming unnecessarily complicated. This formalizes the intuition
behind Occam's razor.

\medskip
\noindent
Epiplexity builds on these ideas. While MDL evaluates which model best
explains a given dataset, epiplexity considers how much meaningful
information can be extracted from data under a limited computational
budget. The more epiplexity the data has, i.e.\ the less of it is
randomness or entropy, the more structure we can extract in order to
learn better models.
The paper also describes a way to measure epiplexity with a neural
network, which we come to in Section~\ref{sec:method}.

Now this sounds obvious. The key is that epiplexity changes based on
the observer. For more powerful models there is more structure that can
be extracted from the data, but for less powerful models epiplexity is
less. The goal is then, given a model, to select the right data so that
the structure the model can extract from it is maximized. Sometimes higher complexity can lead to higher downstream
task performance.

Using this new measure or score for data, we are able to explain the
following empirical results:

\begin{itemize}[leftmargin=1.5em,itemsep=2pt]
\item \textbf{Information through computation:} shows how deterministic
transformations, synthetic data, and dynamical systems can create new
learnable structure.
\item \textbf{The importance of data ordering:} shows that the order or
factorization of data affects the amount of structure models can learn,
even when the underlying information content is unchanged.
\item \textbf{Learning beyond the generating process:} demonstrates
through induction and emergence that models can learn complex, useful
structures that are not explicitly present in the simple rules
generating the data.
\item \textbf{Data selection and generalization:} shows that epiplexity
tracks differences between datasets, correlates with
out-of-distribution performance, helps explain why text pretraining
transfers more broadly than image pretraining, and identifies useful
data selection strategies.
\end{itemize}

Section~\ref{sec:method} goes through the
definition and these results in turn.

%=====================================================================
\section{Epiplexity}
\label{sec:method}
%=====================================================================

Recall, we define epiplexity as meaningful structure or learnable
information that exists in data when an observer has limited
computational resources, so it changes based on the observer. Now here
are some details.

We represent the observer using a program $P$ that generates samples
and assigns probabilities to them within a fixed time limit $T(n)$,
where $n$ is the size of the data. We denote the set of such programs
by $\Prog_T$. The optimal program $P^*$ minimizes the total description
length of the model and the unexplained data given that model:
\begin{equation}
P^* \;=\; \argmin_{P \in \Prog_T}
\Big\{\, |P| \;+\; \Ex\big[-\log P(X)\big] \,\Big\}.
\label{eq:pstar}
\end{equation}
\begin{itemize}[leftmargin=1.5em,itemsep=1pt]
\item $|P|$ is the number of bits to describe the model, so a more
complex model that has absorbed more information takes more bits.
\item $\Ex[-\log P(X)]$ is how much information remains unexplained by
the model.
\item A good model balances being simple with accurately capturing the
data.
\end{itemize}
So the only difference from \eqref{eq:mdl} is that we minimize over
$\Prog_T$ rather than over every computable model, i.e.\ over the
programs our observer could actually run.

\subsection{Epiplexity and time-bounded entropy}

Another way to write these components is as epiplexity and
time-bounded entropy:
\begin{equation}
S_T(X) \;=\; \big|P^*\big|,
\qquad
\Hb_T(X) \;=\; \Ex\big[-\log P^*(X)\big].
\label{eq:SH}
\end{equation}
Taking epiplexity, $S_T$, first:
\begin{itemize}[leftmargin=1.5em,itemsep=1pt]
\item If the data contains simple patterns, a small model can capture
them.
\item If the data contains more complex, learnable structure, a larger
model may be needed to capture it.
\item Therefore, the number of bits needed to describe this optimal
model represents the amount of structural information extracted from
the data.
\end{itemize}
Time-bounded entropy, $\Hb_T$, measures the remaining information that
the model cannot predict or understand given its compute and time
constraints. Together, they represent the total time-bounded
information,
\begin{equation}
\mathrm{MDL}_T(X) \;=\; S_T(X) + \Hb_T(X).
\label{eq:mdlt}
\end{equation}

As an example:
\begin{itemize}[leftmargin=1.5em,itemsep=2pt]
\item Uniformly random data has high entropy but very low epiplexity,
because a simple model can describe it as random without learning any
meaningful patterns.
\item Similarly, data with simple repeating patterns, e.g.\ alternating
$010101\dots$ and $101010\dots$, has low epiplexity because those
patterns can be captured by a very simple model.
\item A pseudorandom number generator gives no epiplexity and high
entropy, since a bounded observer cannot find the seed and can only
code the output as noise.
\item Language data has the highest epiplexity, because it forces the
encoding of many different relationships: grammar, causality, syntax.
\end{itemize}

\begin{center}
\begin{tabular}{@{}lll@{}}
\toprule
\textbf{Data} & $\Hb_T$ & $S_T$ \\
\midrule
Uniformly random data & high & $\approx 0$ \\
$010101\dots$ & low & low \\
PRG output & high & $\approx 0$ \\
Language data & lower & high \\
\bottomrule
\end{tabular}
\end{center}

\subsection{Properties of the two quantities}

If an observer is given more computation time, it may discover patterns
that were previously too difficult to identify. So some time-bounded
entropy can be converted to epiplexity, but overall $\mathrm{MDL}_T$
will not get worse:
\begin{equation}
\mathrm{MDL}_{T'}(X) \;\le\; \mathrm{MDL}_{T}(X)
\qquad\text{when } T' \ge T.
\label{eq:mono}
\end{equation}
This holds because $\Prog_T \subseteq \Prog_{T'}$ when $T' \ge T$, so
the minimization in \eqref{eq:pstar} is over a larger set.

We can also define epiplexity conditionally based on a task: the
information in data $X$ relevant to a task $Y$, rather than all the
information the model can extract, since some information may be
useless for the task. Writing $P^*_{Y|X}$ for the optimal program for
predicting $Y$ from $X$ within the budget,
\begin{equation}
S_T(Y \mid X) \;=\; \big|P^*_{Y \mid X}\big|,
\qquad
\Hb_T(Y \mid X) \;=\; \Ex\big[-\log P^*_{Y \mid X}(Y \mid X)\big].
\label{eq:cond}
\end{equation}
In general, conditional epiplexity measures how much new, learnable
information something provides, given what we already know. For
example, if an LLM already knows a lot, how much new useful information
does training on more data add?

\subsection{How do we actually measure these?}

At a high level, we want to find the model that has low prediction
loss, is as simple as possible, and can be evaluated within a fixed
compute budget $T$. The paper gives two estimators.

\textbf{Prequential coding}~\cite{dawid1984prequential,blier2018description}
estimates epiplexity using the training loss curve of a model. At each
training step, the model predicts the next data point before learning
from it, incurring loss $\ell_t = -\log P_t(x_t \mid x_{<t})$. The
difference between its current loss and its final loss estimates how
much structure it has learned, so epiplexity is approximated by the
area between the training loss curve and its final loss $\ell_\infty$:
\begin{equation}
S_T(X) \;\approx\; \sum_{t=1}^{n} \big(\ell_t - \ell_\infty\big),
\qquad
\Hb_T(X) \;\approx\; n\,\ell_\infty .
\label{eq:preq}
\end{equation}
The final loss point is the data's entropy, i.e.\ its true irreducible
noise as far as this observer is concerned.

\textbf{Requential coding} estimates epiplexity ($S_T$) by measuring how much structural knowledge transfers from a teacher model to a student model over time. First, the teacher model learns the training data across $M$ training steps. After a teacher training step $i$ is completed, we ask the teacher to generate synthetic samples $\widetilde{Z}_i \sim P_{\text{teacher}}^{(i)}$. Since the teacher is computationally bounded, it cannot simply memorize data with random noise; instead, it learns the underlying rules and patterns. As a result, the generated examples contain the patterns the teacher learned, stripped of the raw dataset's random noise.

We feed these synthetic examples to the student model, which tries to guess what comes next. We measure the difference between the teacher's and student's predictions on these samples using KL divergence, $\KL\big(P_{\text{teacher}}^{(i)}(\widetilde{Z}_i) \,\big\|\, P_{\text{student}}^{(i)}(\widetilde{Z}_i)\big)$, and keep improving the student until the KL divergence approaches $0$, meaning the student has learned the teacher model at that step. We then pause the student model, take the next teacher model training step $i+1$, and repeat the process by improving the student model right where it left off. Finally, we output the sum of the KL divergence across all of the student's training steps,
\begin{equation}
S_T \approx \sum_{i} \KL\Big(P_{\text{teacher}}^{(i)}(\widetilde{Z}_i) \,\Big\|\, P_{\text{student}}^{(i)}(\widetilde{Z}_i)\Big),
\label{eq:req}
\end{equation}
which captures the total accumulated structural knowledge that the original teacher model learned over time (epiplexity).

The two methods have different trade-offs.
\begin{itemize}[leftmargin=1.5em,itemsep=2pt]
\item \emph{Prequential} coding is simpler, faster, and uses standard
training loss curves, making it useful for rough estimates and for
comparing datasets. Prequential estimates tend to be several times
larger.
\item \emph{Requential} coding is more rigorous and explicit, but
typically takes 2--10 times more compute. Requential estimates are
often much smaller.
\end{itemize}
Both quantities typically change as compute increases: with larger
models and more training data, models can capture more epiplexity,
while time-bounded entropy decreases.

\begin{center}
\begin{tabular}{@{}lll@{}}
\toprule
& \textbf{Prequential} & \textbf{Requential} \\
\midrule
What it uses & one training loss curve & teacher/student KL \\
Cost & cheap, one run & $2$--$10\times$ more \\
Estimate & several times larger & much smaller \\
Good for & comparing datasets & careful measurement \\
\bottomrule
\end{tabular}
\end{center}

%=====================================================================
\subsection{What epiplexity explains}
\label{sec:results}
%=====================================================================

Now here are some empirical versus theory paradoxes that epiplexity
explains. In each case the classical statement is correct for an
unbounded observer, but stops holding once the observer is limited.

\subsubsection{Paradox \#1: information cannot be created by deterministic transformations}

Traditional information theory says: if you take existing data and
transform it using a deterministic process (a fixed set of rules), you
cannot increase its total information content,
\begin{equation}
\Hb\big(f(X)\big) \;\le\; \Hb(X).
\label{eq:dpi}
\end{equation}
In other words, the output cannot contain more fundamental information
than the original input and the rules used to transform it.

However, this is not true empirically.

\emph{AlphaZero (chess).} AlphaZero~\cite{silver2018alphazero} starts
with relatively simple chess rules and a learning algorithm. Through
extensive computation and self-play, it discovers sophisticated
strategies, tactics, and chess principles. These discoveries seem to
contain much more information than the original program.

\emph{Synthetic data.} AI models can generate synthetic data from
existing data using computational processes, and this synthetic data can
help train other models and improve their capabilities. However, if the
synthetic data is simply a deterministic transformation of the original
data, traditional information theory suggests it cannot contain any
genuinely new information.

\emph{Pseudorandom number generators.} A pseudorandom number generator
takes a small random input, called a seed, and uses a deterministic
algorithm to produce a much longer sequence of seemingly random
numbers. For example, a short seed might generate millions of numbers
that appear unpredictable. Technically, the output contains no more
underlying information than the original seed and algorithm: writing
$X = G(s)$ with $s$ uniform on $k$ bits, $\Hb(X) = k$ and
$K(X) \le k + O(1)$, even though $X$ may be much longer. However,
someone with limited computational resources cannot easily reconstruct
the original seed or predict the output, so for that observer
$\Hb_T(X) \gg k$ while $S_T(X) \approx 0$. Therefore the transformation
creates additional time-bounded information.

Epiplexity illustrates that even though deterministic processes cannot
create new fundamental information, they can produce outputs with
patterns and structures that are useful to learn. Specifically, because
the learner has limited computational resources, it cannot simply
reverse or reproduce the original process. Instead, it must discover
and learn additional patterns, relationships, and structures to
understand and predict the output.

\subsubsection{Paradox \#2: information content is independent of factorization}

Traditional information theory says: the total amount of information
stays the same regardless of the order in which you organize or present
it,
\begin{equation}
\Hb(X) + \Hb(Y \mid X) \;=\; \Hb(Y) + \Hb(X \mid Y).
\label{eq:chain}
\end{equation}

However, this is not true empirically.

\emph{Chess.} The authors train models on chess games presented in two
different orders:
\begin{itemize}[leftmargin=1.5em,itemsep=1pt]
\item \textbf{Forward:} chess moves first, followed by the final board
state.
\item \textbf{Reverse:} final board state first, followed by the moves.
\end{itemize}
Writing $M$ for the moves and $B$ for the final board, these are the
two factorizations of the same joint distribution,
\begin{equation}
P(M,B) \;=\; \underbrace{P(M)\,P(B \mid M)}_{\text{forward}}
\;=\; \underbrace{P(B)\,P(M \mid B)}_{\text{reverse}},
\label{eq:chessfact}
\end{equation}
so by \eqref{eq:chain} they should be equally hard. In practice,
predicting the forward direction is much easier than the backwards
direction: going forward you just apply the rules to reach the final
position, but going backwards from a won position there are many more
move sequences that could have produced it. The reverse ordering
therefore leads to higher entropy and higher epiplexity, since the
model had to learn a more complex problem, even though information
theory says it should be the same in each direction.

\emph{One-way functions.} A one-way function is easy to calculate in
one direction but extremely difficult to reverse. For example,
multiplying two prime numbers is easy, but recovering the original
primes from their product is much harder. Therefore, presenting the
inputs first and then the output is easier to predict than presenting
the output first and asking the model to reconstruct the inputs.

Epiplexity illustrates that although the total underlying information
stays the same, the amount of information that can be learned depends
on how it is presented. Some orderings are harder to predict and
require models to discover more complex patterns and structures,
resulting in higher epiplexity. So modifying or selecting data which
makes it harder to learn, and thus maximizes the epiplexity of the
model, might be a good idea.

\subsubsection{Paradox \#3: likelihood modeling is merely distribution matching}

Traditional information theory says: models trained on data can only
learn to reproduce the underlying data-generating distribution.

However, this is not true empirically.

\emph{Induction.} An author chooses the murderer first and writes the
story around that decision. The reader must do the opposite: infer who
the murderer is by connecting clues. Similarly, generating data can be
simple, while predicting it requires additional reasoning and
inference.

\emph{Hidden information.} The authors hide parts of the input data and
train models to predict the outputs. The models must infer the missing
information from patterns in the available data. This requires learning
additional strategies that were not part of the original
data-generating process.

Epiplexity illustrates that learning to predict data can require
discovering more complex patterns and strategies than were needed to
generate that data. These larger patterns are examples of
\emph{emergence}: complex behaviors that arise from many simple
interactions. In the same way, a model that learns to play chess is
much more complex, or has higher epiplexity, than the program that
encoded those rules.

\subsection{Downstream performance, generalization, and data selection}
\label{sec:ood}

Now how does epiplexity relate to model performance and generalization
in downstream tasks, which was our original goal?

\begin{itemize}[leftmargin=1.5em,itemsep=4pt]
\item Pretraining on internet-scale data like text has led to
remarkable out-of-distribution (OOD) generalization, and the standard
view is that we do not really understand why.

\item Two models can be trained on different data and have the same
loss but different OOD capabilities. Why? One may have learned reusable
patterns and underlying rules, while the other has mostly memorized
surface-level patterns. Epiplexity can measure the amount of reusable
patterns learned, whereas the final loss only reflects $\Hb_T$.

\item Different data can have different structure. Even though images
contain enormous amounts of information, much of it is pixel-level
randomness, e.g.\ the exact color of every pixel, so image data has low
epiplexity and more time-bounded entropy. Text contains more learnable
relationships, concepts, and patterns. It is convenient to write
\begin{equation}
\rho_T(X) \;=\; \frac{S_T(X)}{\mathrm{MDL}_T(X)}
\label{eq:rho}
\end{equation}
for the fraction of the extracted information that is structure rather
than noise: images have a large $\mathrm{MDL}_T$ but a small $\rho_T$,
while text has a much larger $\rho_T$. This helps explain why language
pretraining produces capabilities that transfer across many different
domains.

\item Language data forces the encoding of many different
relationships, such as grammar, causality and syntax. The model thus
builds richer representations that capture much more general concepts,
which can be transferred to other OOD tasks like robotics and VLA
models. This is why we might use language data for pretraining.

\item By converting images into discrete tokens, VQ
tokenization~\cite{vandenoord2017vqvae} boosts epiplexity, shifting the
model's focus from raw pixels to high-level semantic structure.

\item Given enough computing power, a model eventually extracts most of
the learnable structure available in a fixed dataset. To learn more,
you need more data containing additional structure, not simply more
compute.

\item Instead of selecting data based only on quality, diversity, or
benchmark performance, we could prioritize data that teaches models the
most reusable structure, i.e.\ the highest epiplexity. We can train
models on different datasets and look at the training loss area in
\eqref{eq:preq}, then use that base model as the pretrained version, or
use requential estimation instead. We can also use Adaptive Data
Optimization (ADO)~\cite{jiang2024ado} as an indicator of epiplexity.
ADO checks how fast learning progresses on each data source: if the
loss drops quickly, that suggests the model is successfully discovering
underlying patterns and structure, so we keep that dataset.
\end{itemize}

So we can try to select data not just to minimize in-distribution loss,
which is entropy, but instead to transform data so as to maximize
high-value and reusable structure.

\subsection{Discussion}
\label{sec:conc1}

To conclude the analysis of the paper:

\begin{itemize}[leftmargin=1.5em,itemsep=3pt]
\item What a model can learn depends not only on how much data it has,
but also on its computational resources, such as time, processing
power, and model size.
\item The authors introduce epiplexity, which measures how much useful
structure a model can extract from data, separating
predictable structure from random information (entropy).
\item How data is ordered, formatted, broken down, or transformed
affects what a model learns. This helps explain why curriculum
learning, data augmentation, and synthetic data can improve performance
even without reducing training loss.
\item The paper connects information theory, cryptography, algorithmic
statistics, and learning theory. In particular, it uses the concept of
one-way functions from cryptography to show that some patterns can be
difficult for computationally limited models to discover.
\item Traditional PAC learning theory~\cite{valiant1984theory} focuses
on how much data is needed to learn something accurately, i.e.\ sample
complexity, while the authors argue that we should also consider how
much computation is needed to extract the underlying patterns. This is
consistent with what is already known in computational learning theory,
where the existence of one-way functions implies the existence of
concept classes that are not efficiently
learnable~\cite{kearnsvazirani1994}.
\item The authors suggest that epiplexity could help explain
generalization and transfer learning, why some tasks need larger models
or longer training, and how to choose or generate better training data.
\end{itemize}

%=====================================================================
\section{Epiplexity and Learning Theory}
\label{sec:hardness}
%=====================================================================

Now how does epiplexity compare to learning theory?

In learning theory and sample complexity, we often ask how many
examples do we need before we can learn something accurately and make
minimal errors on the test distribution. For a finite concept class
$\mathcal{C}$, the standard answer is that
\begin{equation}
m \;\ge\; \frac{1}{\epsilon}\Big[\ln|\mathcal{C}| + \ln\big(1/\delta\big)\Big]
\label{eq:pac}
\end{equation}
i.i.d.\ examples are enough so that, with probability at least
$1-\delta$, any hypothesis consistent with the training data has error
less than $\epsilon$~\cite{kearnsvazirani1994}. For infinite classes we
replace $\ln|\mathcal{C}|$ with the VC
dimension $d$~\cite{vapnik1971uniform} and get
$m \ge \frac{8}{\epsilon}[d\ln(16/\epsilon) +
\ln(2/\delta)]$~\cite{blumer1989learnability}.

If we dive deeper, we see that the $\ln|\mathcal{C}|$ term is related
to the size of a concept, which is the number of bits needed to specify
it, i.e.\ the length of its representation. More simply,
$\ln|\mathcal{C}|$ is essentially the number of bits we need to write
down which hypothesis we picked, and the PAC
definition~\cite{valiant1984theory} requires the number of training
examples to be polynomial in $\mathrm{size}(c^*)$, among other things.

This means sample complexity is already counting model bits, which is
the same $|P|$ term that shows up in \eqref{eq:pstar}. The difference
is which side of the problem we are measuring:
\begin{itemize}[leftmargin=1.5em,itemsep=3pt]
\item $\ln|\mathcal{C}|$, the VC dimension, and Rademacher
complexity~\cite{bartlett2002rademacher} all measure the \emph{concept
class}. They tell us how powerful our concept or model is, and
therefore how much data we need before we can trust it.
\item Epiplexity measures the \emph{data} instead, holding the observer
fixed. It tells us how many bits of structure this particular dataset
gives to a model with budget $T$.
\end{itemize}
Thus, sample complexity says how much data we need in order to
generalize, while epiplexity says how much of the data we already have
our model can actually use.

Another difference between both approaches is how computation is
represented in sample complexity and in epiplexity:
\begin{itemize}[leftmargin=1.5em,itemsep=3pt]
\item The sample complexity bounds above say nothing about computation
at all, since they only count examples.
\item PAC learning adds it as a separate condition, by requiring the
algorithm to run in polynomial time, but this is a yes or no condition
where either we can learn the class efficiently or we cannot.
\item Epiplexity takes that gap and makes it a number instead of a yes
or no answer.
\end{itemize}

This means that at the extremes both sample complexity and epiplexity
agree. For example, a random dataset is not efficiently learnable and
also has no epiplexity, since the best our model can do is code it as
noise. At the other end, a dataset with a simple repeating pattern
needs very few examples to learn and also has low epiplexity, since a
very small model is enough to capture it. However, in between, the
sample complexity results cannot say anything, but epiplexity can still
tell us that one dataset gives our model more usable structure than
another. We can formalize both halves of this claim as follows.

\begin{theorem}[Random data has no epiplexity]
\label{thm:random}
For uniform random noise $X = U_n$ on $\{0,1\}^n$ and any
at-least-linear time bound $T(n) = \Omega(n)$, epiplexity is constant:
\[
S_T(X) = O(1).
\]
\end{theorem}

\begin{proof}
We use Lemmas 15 and 16 of~\cite{finzi2026epiplexity}.
By Lemma 15, the total description length is bounded by
\[
S_T(X) + H_T(X) \leq n + O(1).
\]
Here, $S_T(X)$ represents the size
of the model, while $H_T(X)$ represents the time-bounded entropy,
corresponding to the remaining unexplained bits.

By Lemma 16, pure noise cannot be compressed below $n$ bits.
Therefore,
\[
H_T(X) \geq n.
\]
Even a model that can learn complex relationships must spend at
least $n$ bits to encode pure noise.

Combining both bounds gives
\[
S_T(X) \leq (n+O(1))-H_T(X)
\leq (n+O(1))-n
= O(1).
\]

In other words, because the random noise already uses up the full
$n$-bit budget, there is no compression benefit to building a larger
model. The optimal model stores almost nothing because there is
no structure to learn, keeping its epiplexity constant.
\end{proof}

\begin{theorem}[Pseudorandom data has limited epiplexity]
\label{thm:middle}
Suppose secure pseudorandom functions exist. Then,
there exist datasets $X_n$---such as input-output pairs
$(x,F_K(x))$---that cannot be learned well by any small, fast
model. In particular, any efficient model needs at least
$\Omega(\log n)$ bits of capacity/description length to learn this data well. 
\end{theorem}

\begin{proof}[Proof sketch]
We follow the main idea of Theorem 10 in~\cite{finzi2026epiplexity}
and prove the result by contradiction.

Consider a dataset $Z=(x,F_K(x))\in\{0,1\}^n$, where $x$ consists
of $m$ random bits, $n=\Theta(m)$, and a pseudorandom function $F_K$  with a
$m$-bit key $K$ that
can easily compute $F_K(x)$. Without the key, the output
is indistinguishable from random.

First, notice that we can build a simple baseline model that stores
the key $K$ and uses it to compute $F_K(x)$. This model makes no
prediction errors. Its description requires $m$ bits to store the
key, $O(1)$ bits for the code implementing $F_K$, and another
$m$ bits to store $x$. Therefore, its total description length is
\[
L=2m+O(1).
\]

Now, suppose there is a small, efficient model $Q$ that learns the
dataset at least as well as this baseline. In other words, assume
its expected log-loss (encoding cost) is at most $L$ aka the baseline model's cost for memorizing the key.

We will use $Q$ to create a set of input-output pairs that it
considers highly likely:
\[
A_Q=\{(x,y):Q(x,y)\geq 2^{-2L}\}.
\]
Since all the probabilities assigned by $Q$ must sum to one,
there can be at most $2^{2L}$ pairs in this set. 
Note that since there are $2^n$ possible input-output pairs in total.
Since $n$ is chosen large enough that $n-2L=\Omega(m)$, a uniformly
random pair has a very small chance of belonging to $A_Q$:
\[
\Pr_{x,y}[(x,y)\in A_Q]
\leq \frac{2^{2L}}{2^n}
=2^{-\Omega(m)},
\]
where $(x,y)$ is chosen uniformly at random from $\{0,1\}^n$.

But for the actual PRF examples, the situation is different.
Since the expected log-loss of $Q$ is at most $L$,
Markov's inequality gives
\[
\Pr_x[-\log_2 Q(x,F_K(x))>2L]
\leq \frac{L}{2L}=\frac{1}{2}.
\]
Thus, if we rearrange the condition $-\log_2 Q(x,F_K(x))>2L$, then with probability at least $1/2$ we see that,
\[
Q(x,F_K(x))\geq 2^{-2L}.
\]
By the definition of $A_Q$, this implies
\[
\Pr_x[(x,F_K(x))\in A_Q]\geq \frac{1}{2}.
\]

More simply, this means that at least half of the real
PRF examples fall inside $A_Q$, while only an exponentially small
fraction of uniformly random pairs do.

This gives us a way to distinguish PRF outputs from random outputs.
Given a pair $(x,y)$, we simply check whether $Q(x,y)$ is at least
$2^{-2L}$. If it is, we guess that $y=F_K(x)$; otherwise, we guess
that $y$ is random.

The test would distinguish the output of $F_K$ from a truly random
string with a noticeable advantage. This contradicts the security
of the pseudorandom function. Thus, a fixed small model $Q$ cannot
learn the data well for many choices of the key.

To finish the argument, we need to rule out all small models, rather
than just one fixed model. There are at most $2^{s+1}$ programs
with description length at most $s$. By PRF security, each efficient
program has only negligible probability of distinguishing real PRF
outputs from random outputs. Applying a union bound over all these
programs gives $2^{s+1}\operatorname{negl}(m)$ which is still negligible.

Therefore, with overwhelming probability over the choice of key
$K$, none of the models with description length $O(\log m)$ can
learn the data well. In particular, there must exist a key for
which any model that learns the data well requires description
length at least
\[
\Omega(\log m)=\Omega(\log n).
\]
\end{proof}

So a dataset can contain plenty of information in the sense of
\eqref{eq:pac} and still be close to useless to a bounded model. We
dive into this particular case with robot data in
Section~\ref{sec:robotics}.

%=====================================================================
\section{Epiplexity and Robot Learning}
\label{sec:robotics}
%=====================================================================

Robotics is one field where we can apply this framework of epiplexity.
Specifically, we can use epiplexity to explain many current empirical
results within robotics, and to help tackle existing challenges within
robot learning. We first describe where the field currently is and what
makes robot data hard, and then go through the results that epiplexity
helps explain.

\subsection{Hardness of robot data}

We can begin by briefly describing where the field of robot learning
currently is. The goal is to build generalist foundation models that
can understand instructions, perceive their surroundings, and perform a
variety of robotics tasks, in the same way that language models are
generalist across text tasks. The current state of the art is the
family of vision-language-action (VLA) models: we usually take a
pretrained vision-language model (VLM) and then fine-tune it with robot
data, so that given the sensor readings and an instruction it outputs
the action to take. RT-2~\cite{brohan2023rt2},
OpenVLA~\cite{kim2024openvla} and $\pi_0$~\cite{black2024pi0} all
follow this recipe.

The challenge here is the robot data itself. This is a new domain, and
nothing like it exists at scale on the internet yet. Instead, many
groups have put in a lot of effort into collecting it, for example
RoboCasa~\cite{nasiriany2024robocasa},
DROID~\cite{khazatsky2024droid}, LIBERO~\cite{liu2023libero} and Open
X-Embodiment~\cite{open_x_embodiment_2024}.

Now there are some obstacles within robot data. The first is simply
that collecting it is expensive. It also comes in a few different
forms: \emph{demonstration data}, where a human shows a robot how to
perform a task; \emph{teleoperation data}, where a human remotely
controls a robot and we record its movements and actions; and
\emph{simulation data}, where robots practice tasks in virtual
environments to generate additional training examples.

Recall that in robotics the goal is for the robot to use the sensor
data in order to generate an action for a specific goal, often given as
a language instruction. More formally, the data contains two different
types. \emph{Sensor data} is what the cameras, depth sensors, tactile
sensors and joint-position sensors record about the robot's environment
and state. \emph{Action data} is the record of exactly what the robot
did, including the movement commands and motor positions.

Beyond the cost, we run into two further challenges.
\begin{itemize}[leftmargin=1.5em,itemsep=3pt]
\item \textbf{Data quantity and quality.} A lot of this data is not
actually helpful or relevant to the task. It is collected at high
frequency, so it is very repetitive, and most of the remaining bits are
pixel-level randomness and sensor noise. Mathematically,
\begin{equation}
\mathrm{MDL}_T(X_{\text{robot}}) \;\text{large},
\qquad
\rho_T(X_{\text{robot}}) \;\text{small}.
\end{equation}
So it seems that simply scaling up robot data the way we scale up text
does not work as well. If $\rho_T$ is small, collecting more hours
mostly buys more noise.
\item \textbf{Data metrics.} We train our policy on whatever we can
collect and then report the in-distribution imitation loss. But this
does not predict transfer very well, and the robot often still performs
poorly in the real world.
\end{itemize}

So the issue we face is that even after collecting robot data and
training these foundation models on it, there is no way to know whether
that data will actually be helpful for our downstream model. We are
basically guessing, and that is not a scalable strategy, especially
since robot data, unlike text, is costly and not freely available on
the internet. This is why we turn to epiplexity. Because it measures
the useful structure in data, it can help us pick what kind of data is
worth collecting and worth training on.

\subsection{Applying epiplexity in robotics}
\label{sec:applying}

Epiplexity provides intuition for why several fixes within robotics
work the way they do. We go through three of them: choosing which
simulated or additional data to train on, choosing how to order and
condition the data, and choosing how to tokenize the actions.

\subsubsection*{Simulation data and which data to keep}

First, we can look at learning from simulation data. In robotics we
often randomize a simulator's textures and masses in order to provide
more distinct and diverse data for our robot to work
with~\cite{tobin2017domain}. Based on classical information theory,
since these transformations are deterministic they should add nothing
to the model, but empirically this is what makes sim-to-real work. Why?
Epiplexity has an answer. The model can no longer just memorize the
data, since the same object now looks different every time. Instead the
more diverse data gives it more learnable structure, so it has to
develop relationships between variables rather than taking shortcuts.
In other words, domain randomization adds epiplexity, and that is what
makes simulation work.

We can sharpen this in other cases as well, since blanket
domain-randomized simulation data is not always helpful, and we might
already have a model trained on some real data. To choose which
simulation data, or which additional data, might help, we can use
conditional epiplexity \eqref{eq:cond}: given what the real data
already teaches, which synthetic trajectories add structure instead of
noise? Several papers have tried this.
\begin{itemize}[leftmargin=1.5em,itemsep=3pt]
\item RoboDrop~\cite{xu2026robodrop} uses the gradients induced by each
example to identify samples whose learning signal aligns with and helps
the model's training objective. More simply, this approximates whether
an example adds useful structure given what the model has already
learned.
\item LeCuration~\cite{sengupta2026lecuration} uses a small world
model, which predicts the future of the environment based on an action,
to organize and select demonstrations for training a larger model. It
removes outlier or anomalous examples, i.e.\ the samples that are
mostly random noise and carry little learnable structure or epiplexity.
\item \emph{Where Small Mistakes
Matter}~\cite{ciftci2026criticality} notices that instead of training
on a whole trajectory, we can apply the same idea at the trajectory
level: some parts of a trajectory contain more useful information than
others, so we only include the relevant parts that add structure, i.e.\
epiplexity.
\end{itemize}

\subsubsection*{Data ordering and goal conditioning}

Another area that epiplexity helps explain is data ordering and
conditioning within robotics. Classically, we believe that order does
not matter. However, in language models we have the concept of the
reversal curse~\cite{berglund2024reversal}: if a model is trained on
``$A$ is $B$'' then it is often not able to answer ``what is $B$?'',
even though it can answer in the other direction. This is also
demonstrated in robotics through a concept known as hindsight
relabeling or goal-conditioned
learning~\cite{andrychowicz2017her,ghosh2021gcsl}. For a trajectory
$\tau = (s_0, a_0, \ldots, s_H)$ with a final state or achieved goal
$g$, we can teach our model to do one of two things: learn to predict
the next state, which is a forward dynamics model, or give it the final
state and learn to predict the action instead, which is
goal-conditioned:
\begin{equation}
\underbrace{\prod_t P\big(s_{t+1} \mid s_t, a_t\big)}_{\text{forward dynamics}}
\qquad\text{versus}\qquad
\underbrace{\prod_t P\big(a_t \mid s_t, g\big)}_{\text{goal-conditioned}} .
\label{eq:gcfact}
\end{equation}

Classically, the resulting models should be quite similar. However,
empirically we notice that the representations get better in the
goal-conditioned policy:
\begin{itemize}[leftmargin=1.5em,itemsep=1pt]
\item Forward is easy --- apply the dynamics and step.
\item Backward is hard --- many action sequences reach the same goal.
\end{itemize}
So the goal-conditioned factorization has higher $S_T$, just like the
reverse chess ordering in \eqref{eq:chessfact} did. Epiplexity explains
why: the harder direction leaves more learnable structure for the model
to pick up, which is what gives the better representations.

\subsubsection*{Action tokenization}

Finally, we can analyze tokenization within robot learning. In
practice, an action a robot takes is continuous, since joint velocities
and end-effector poses are real-valued. However, these models cannot
output continuous representations and must instead output discrete
tokens. One simple way of doing this is through binning each action
dimension into a fixed number of intervals~\cite{pertsch2025fast}.

Now, empirically in robotics we observe that having more and smaller
bins, i.e.\ losing less of the original information, does not predict
the quality of the policy~\cite{chen2026actiontok}. That seems absurd,
so why is that? Epiplexity has an answer: throwing away detail is fine,
as long as we do not throw away the compositional structure along with
it. This is exactly what
\eqref{eq:rho} would predict: what matters is the structural fraction
$\rho_T$, not the total information we kept. By losing information we
force the model to learn a much harder problem, so it has to learn more
complex patterns instead.

Mathematically, if $q_\Delta$ quantizes the data using bin width
$\Delta$, then
\begin{equation}
\Delta \;\longmapsto\; S_T\big(q_\Delta(X)\big)
\end{equation}
should be low for both very small and very large $\Delta$. With very
small bins, the model wastes its capacity learning how small sensor
changes map to finer bins. With very large bins, quantization removes
useful structure from the data and the model is unable to learn
relationships. So there is a peak somewhere in the middle. That peak is
exactly the ``how coarse should the action tokens be?'' question that
is currently answered by trial and error. With epiplexity, we could
instead find the ideal amount of binning, where enough information is
preserved while maintaining the hardness of the problem.

\subsubsection*{What this changes}

Putting it together, using epiplexity in robotics can change what we
would optimize. The default is to collect more demonstrations and push
down in-distribution loss. The epiplexity view says to ask instead
which collection protocols, relabelings, tokenizations and
randomizations maximize the structure a policy can extract. This might
even mean accepting a higher training loss when it buys more structure,
which is the opposite of what the usual metric rewards, but it might
lead to our goal of models being able to generalize better to
downstream tasks.

The encouraging part is that recent robotics work has partly converged
on this already: curation by learning
progress~\cite{xu2026robodrop,sengupta2026lecuration}, tokenization
chosen by something other than reconstruction
error~\cite{chen2026actiontok}, and representation-centric rather than
data-centric scaling~\cite{yang2026beyond}. Epiplexity adds a common
vocabulary for those results, and in principle a number.

%=====================================================================
\section{Experiments}
\label{sec:experiments}
%=====================================================================

In Section~\ref{sec:applying}, we predicted that the epiplexity of
robot actions, $\Delta \mapsto S_T(q_\Delta(X))$, would be low for
both very coarse and very fine discretizations, with a peak somewhere
in between. We now test this prediction on real robot data. All code
and experimental results are available at
\url{https://github.com/noelkelias/robot-epiplexity}.

\subsection{Setup}

We use LIBERO~\cite{liu2023libero}, a dataset of robot demonstrations
for household tasks. We train on LIBERO-90 and evaluate action
prediction error on LIBERO-10, which contains tasks not seen during
training. At each step, the robot observes its current state, including the
gripper position, gripper opening, and joint angles. It then produces
an action represented by 7 continuous values between $-1$ and $1$.

To convert these actions into tokens, we divide each action dimension
into $K$ equally sized bins. We test values of $K$ ranging from 8 to
$4{,}096$. We use a small transformer that observes the previous 10
steps and predicts the next action one token at a time. To study the
effect of model capacity, we vary the model size from roughly 30K to
3.2M parameters.

We estimate epiplexity using prequential coding
\eqref{eq:preq}. The model makes predictions on each batch before
learning from it. As training progresses, its predictions improve.
The accumulated improvement in prediction loss measures how much
structure the model learns from the data. We remove the contribution
from simply learning how frequently each bin appears, since this
quantity naturally changes with $K$.

Now there is one complication: increasing the number of bins
also increases the output space and reduces the number of examples
per bin. Either effect could change the measured epiplexity, even
without meaningful structure in the actions. To account for this, we train a \emph{shuffled control} for every
experiment. We randomly shuffle the actions across the dataset, so
the model sees the same action values and bin frequencies but loses
the relationship between the robot's observations and its actions.
This lets us separate learnable structure from effects caused by the
discretization itself. All results are averaged over 3 random seeds.

\begin{figure}[t]
\centering
\includegraphics[width=\linewidth]{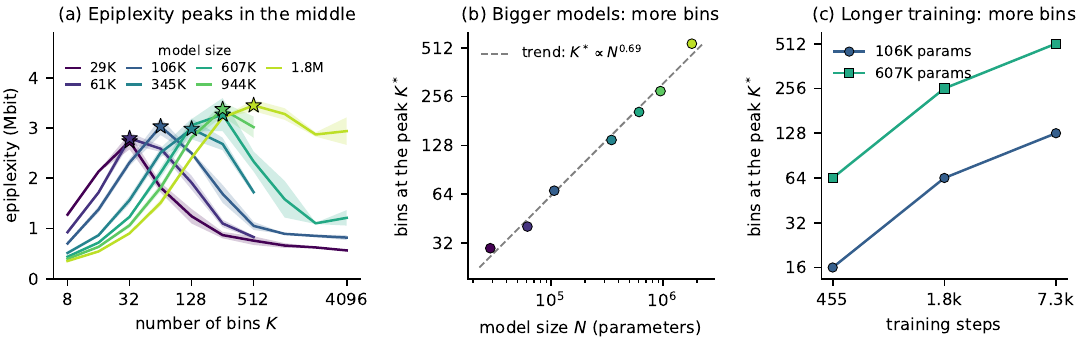}
\caption{(a) Epiplexity as a function of the number of bins per action
dimension, for different model sizes. Shading shows $\pm$1 s.d. over
3 seeds, and stars mark the peaks. (b) The bin count at the
peak, $K^*$, increases with model size. (c) It also increases with
training time when the model size is fixed.}
\label{fig:headline}
\end{figure}

\subsection{Epiplexity peaks at an intermediate resolution}

Figure~\ref{fig:headline}a shows the behavior we predicted: epiplexity
is low for both coarse and fine discretizations, and reaches a maximum
at an intermediate number of bins. Why? With too few bins, the
discretization removes useful detail, leaving little structure for the
model to learn. With too many bins, the actions retain more detail, but
the model does not have enough capacity to learn that detail in a
single pass. Between these two extremes, there is a resolution that
allows the model to capture the most structure. We denote this
resolution by $K^*$.

The key is that the location of this peak depends on model size. Larger
models peak at finer discretizations (Table~\ref{tab:peaks}). In other
words, increasing model capacity allows the model to extract
structure from more detailed action representations.
Mathematically, across the models we tested, the peak follows an
approximate power law in model size $N$, $K^* \propto N^{0.7}$
(Figure~\ref{fig:headline}b).

\begin{table}[t]
\centering
\small
\begin{tabular}{@{}lcccccccc@{}}
\toprule
Model size & 29K & 61K & 106K & 345K & 607K & 944K & 1.8M & 3.2M \\
\midrule
Bins at the peak, $K^*$ & 32 & 32 & 64 & 128 & 256 & 256 & 512 & 1024 \\
\bottomrule
\end{tabular}
\caption{The number of bins at which epiplexity peaks for each model
size. The 61K, 345K, and 944K models were added in later experiments
with new random seeds and follow the same trend.}
\label{tab:peaks}
\end{table}

Could this peak simply be an artifact of the larger output space or
the smaller number of examples per bin? Our shuffled control suggests
otherwise. It does not show a comparable peak, and subtracting its
contribution leaves every peak location unchanged.

\subsection{More training also moves the peak to finer resolutions}

Epiplexity depends not only on model size but also on the available
training compute. We therefore ask whether giving the same model more
training time produces a similar shift in the peak. To test this, we keep the model and dataset fixed and vary the number
of training steps in the single pass through the data by changing the
batch size. The result is consistent with the model-size experiments:
more training steps allow the model to learn structure at finer
resolutions. Increasing the number of steps from roughly 450 to
7{,}300 shifts the peak to a resolution about 8 times finer for both
model sizes we tested (Figure~\ref{fig:headline}c).

Together, these results suggest that the finest useful action
resolution depends on both model capacity and training compute.
Larger models and longer training allow the model to capture
structure at increasingly fine levels of detail.

\subsection{Does the result depend on how we measure epiplexity?}

So far, we have used prequential coding, which is computationally
efficient but only provides a heuristic estimate of epiplexity.
So could the observed peak be an artifact of the estimator? To
investigate this, we also evaluate requential coding \eqref{eq:req},
which provides an actual code and therefore a true upper bound. In
this setup, a teacher model learns from the real actions, while a
student model only receives samples generated by the teacher. The
difference between their predictions is measured through the total
KL divergence accumulated during training. Since requential coding
is several times more expensive, we evaluate it on three model sizes.

\begin{figure}[t]
\centering
\includegraphics[width=\linewidth]{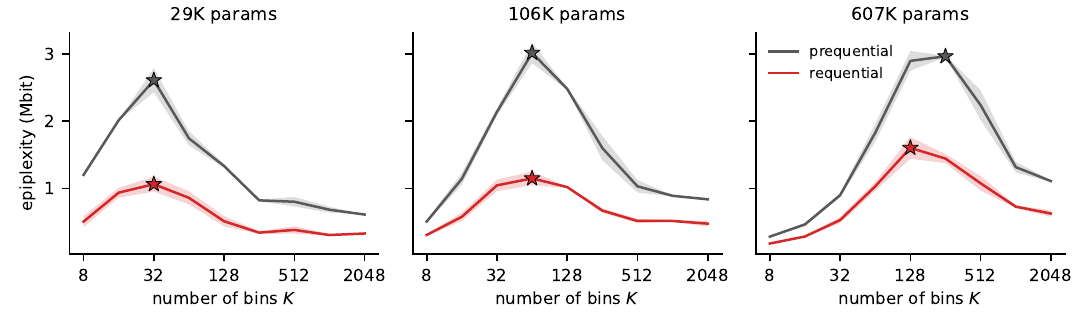}
\caption{Prequential and requential epiplexity from the same
experiments, both after subtracting the shuffled control, for three
model sizes. Shading shows $\pm$1 s.d. over 2 seeds, and stars mark
the peaks.}
\label{fig:requential}
\end{figure}

Figure~\ref{fig:requential} shows that requential coding produces the
same overall pattern: epiplexity peaks at an intermediate resolution,
and the peak moves toward finer bins as model size increases. The
absolute estimates are smaller than those from prequential
coding, consistent with the findings of \citet{finzi2026epiplexity}. There is also one practical difference:
requential coding cannot easily separate the cost of learning the
frequency of each bin. At very fine resolutions, the student must
also learn these frequencies. Subtracting the shuffled control helps
remove this contribution.

Overall, the agreement between the two estimators suggests that the
observed peak is not simply an artifact of prequential coding.

\subsection{Next steps}

These experiments raise several questions for future work.

\begin{itemize}[leftmargin=1.5em,itemsep=3pt]

\item \textbf{Choosing a discretization for robot policies.}
The discretization that gives the lowest action prediction error is
coarser than the one that maximizes epiplexity. Thus, the epiplexity
peak identifies the finest resolution at which the model can still
learn substantial structure, rather than the best resolution for
controlling the robot. This difference is expected: epiplexity
captures all learnable structure, including fine details that may not
help the robot complete a task. Developing a task-specific measure of
epiplexity is a natural next step.

\item \textbf{Understanding the effect of noise.}
In synthetic trajectory experiments, adding noise reduced
epiplexity but did not change the location of the peak. We do not
yet know why, and this needs further study.

\item \textbf{Limits of the dataset's resolution.}
LIBERO's position actions contain only about 700 distinct values.
This means that the largest model's peak, at $1{,}024$ bins, is
already at or slightly beyond the dataset's own resolution. Further
experiments with higher-resolution action data would help determine
whether the observed scaling continues beyond this point.

\end{itemize}

%=====================================================================
\section{Conclusion}
%=====================================================================

To summarize the takeaways and next steps from this work:
\begin{itemize}[leftmargin=1.5em,itemsep=4pt]
\item Classical explanations and methods for understanding data,
learning and complexity often do not hold up empirically.

\item One such alternative measure is epiplexity $S_T$, which measures
the learnable structure within the data for a given model. Epiplexity
tells us how many bits of useful structure a bounded model can actually
extract, and separates that from time-bounded entropy $\Hb_T$, the part
it cannot explain. The final training loss only reflects $\Hb_T$, which
is why two models trained to the same loss can still generalize very
differently.

\item Epiplexity also sits next to the way learning theory usually
measures hardness rather than replacing it
(Section~\ref{sec:hardness}).

\item This is especially applicable within the field of robotics. Data
samples and collection are costly and often do not lead to results, so
we can use epiplexity as an overall number and framework for
understanding these empirical results and for deciding which data to
collect and train on.

\item On robot actions, epiplexity is low for both coarse and fine
discretizations, and reaches a maximum at an intermediate number of
bins. Larger models and longer training allow the model to capture
structure at increasingly fine levels of detail
(Section~\ref{sec:experiments}).

\item Two observers with the same budget and different inductive biases
will not extract the same structure, so epiplexity is really a property
of a data and observer pair rather than of the data alone.

\item More accurate estimation. The prequential and requential
estimates can be quite different, several times apart, so neither
should be read as the exact bit count and the measurement needs to be
made more accurate empirically.

\item The link to downstream performance is only a correlation. The
framework claims $S_T$ predicts transfer and the experiments support
it, but there is no result proving it.

\end{itemize}

\bibliographystyle{styles/iclr2027_conference}
\bibliography{references}

\end{document}